\documentclass[10pt,twocolumn,letterpaper]{article}

\usepackage[margin=0.75in]{geometry}
\usepackage{fontspec}
\usepackage{xspace}
\usepackage[dvipsnames]{xcolor}
\usepackage{graphicx}
\usepackage{amsmath,amssymb}
\usepackage{booktabs}
\usepackage[numbers,sort&compress]{natbib}
\usepackage[font=small]{caption}
\usepackage[font=footnotesize,skip=3pt,subrefformat=parens]{subcaption}
\usepackage[shortlabels,inline]{enumitem}
\usepackage[hidelinks]{hyperref}
\usepackage[capitalize]{cleveref}
\crefname{section}{Sec.}{Secs.}
\Crefname{section}{Section}{Sections}
\crefname{table}{Tab.}{Tabs.}
\Crefname{table}{Table}{Tables}

\newcommand{\thetitle}{CLEMENS: Controllable Learning for Multi-Degradation Image Restoration and Enhancement with Selectivity}
\title{\Large\bfseries \thetitle}
\author{Qiyu Yang \quad Fayang Liu \quad Tingyu Yang \quad Yuchen Zhang \\
Yuan Cheng \quad Xiaoyun Yuan \\[0.7em]
\normalsize Shanghai Jiao Tong University}
\date{}

\begin{document}
\maketitle
\begin{abstract}

Real-world images often contain interacting degradations that obscure visual information while shaping scene appearance. In photographic restoration, improving visibility while preserving the desired atmosphere requires different degrees of correction rather than uniform removal. Achieving this balance is difficult because most all-in-one image restoration (AIOIR) methods commit to a single fully-clean target, offering limited flexibility for such objectives. To this end, we propose CLEMENS, which extends existing AIOIR methods to selective, strength-adjustable correction via a decompose–recompose design. Specifically, an all-in-one module decomposes the input into a coarse clean reconstruction and a residual degradation pattern; conditioned on these estimates and the original observation, a pretrained one-step diffusion module then performs the reconstruction. Multi-mode training combined with classifier-free guidance further realizes control over which degradations are removed and how strongly, while gated skip connections preserve structure and texture. CLEMENS achieves state-of-the-art reconstruction fidelity on WeatherBench and the best perceptual quality with competitive fidelity on CDD-11; on CCDD-11, it accurately removes only the target degradations while preserving non-target ones, and adjusts removal strength continuously. This gives photographers control over how visibility is recovered and atmosphere is retained.
\end{abstract}
\begin{figure*}[t]
\centering
\includegraphics[width=\textwidth,trim=25bp 10.5bp 94.5bp 5bp,clip]{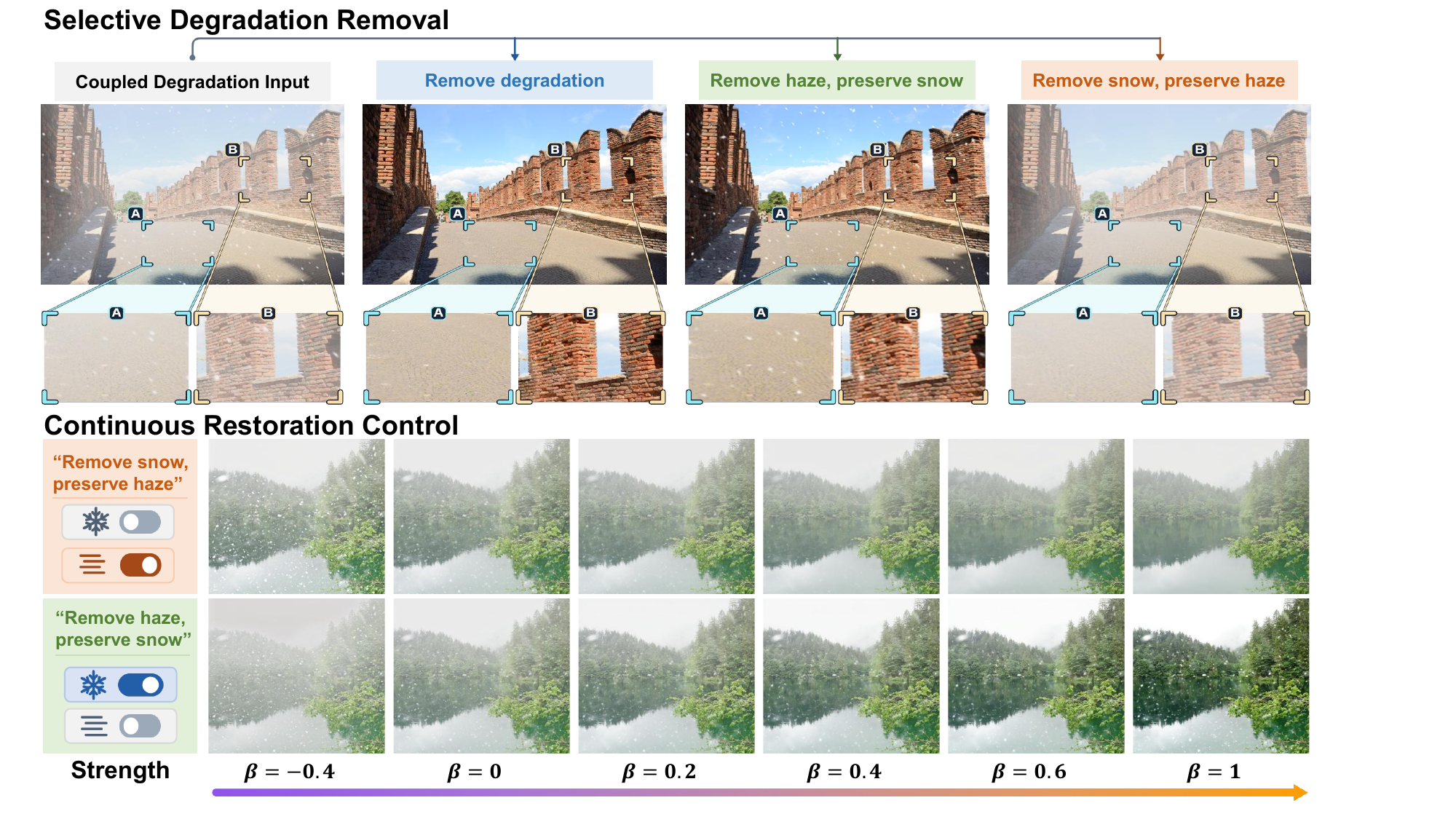}
\caption{\textbf{Selective and strength-controllable restoration with CLEMENS.} Top: Joint or selective removal of haze and snow. Bottom: $\beta$ controls the selected degradation from enhancement ($\beta<0$), through preservation ($\beta=0$), to removal ($\beta=1$), while retaining the other degradation.}
\label{fig:teaser}
\end{figure*}
\vspace{-12pt}
\section{Introduction}
\label{sec:intro}
Real-world images are often affected by multiple degradations at once. For example, a photograph taken in rainy weather may contain both rain streaks and haze, while poor illumination can further obscure scene details. All-in-one image restoration (AIOIR) seeks to handle diverse degradations with a single model. In practice, users may wish to restore images according to their preferences. For instance, they may want to remove rain streaks while retaining haze to preserve the scene's atmosphere, or obtain results with varying degrees of rain removal. Restoration under compound degradations therefore calls for control over both degradation selection and removal strength.

Existing AIOIR methods have achieved strong restoration performance. Conventional approaches~\cite{li2022airnet,potlapalli2023promptir,zamfir2025moceir} emphasize fidelity to a clean reference (ground truth), achieving high PSNR and SSIM, yet tend to oversmooth textures under severe degradations. Generative approaches, particularly diffusion models, leverage pretrained priors to recover plausible fine details, yielding richer textures and better perceptual quality; one-step diffusion (OSD) further improves efficiency through distillation. However, these advances concern restoration quality, not controllability: standard AIOIR formulations still map a degraded image to a single clean target, providing limited control over which degradations are removed and at what strength.

To enable such control, selective restoration requires compound-degradation data with aligned targets that specify what to preserve. CDD-11~\cite{guo2025onerestore} provides diverse compound degradations, and its extension CCDD-11~\cite{kim2027cure} pairs each clean image with multiple degraded versions for selective training. Yet different degradations are coupled, so removing one alters the others, making it difficult to remove only the target while keeping the overall image consistent. However, paired supervision alone does not enable a single model to selectively remove different degradations with adjustable strength. Achieving such controllability further requires dedicated training and inference strategies.

To meet these requirements, we propose \textbf{CLEMENS} (\cref{fig:framework}), a controllable AIOIR framework with a decompose–recompose design: the degraded input is first decomposed into a coarse clean reconstruction and a residual degradation pattern, and a pretrained diffusion prior then reconstructs the output conditioned on the two decomposed estimates, with control over which degradations are removed and how strongly. The decomposition disentangles scene content from degradation appearance, providing complementary references for reconstruction. The one-step diffusion module leverages generative priors to recover plausible scene details from these references and the original observation. Controllability is built into this reconstruction by multi-mode training, which teaches the model to distinguish removal from preservation objectives, and classifier-free guidance, which interpolates the two modes at inference to adjust removal strength continuously. Gated encoder-to-decoder skip connections further compensate for detail loss during latent compression, preserving spatial and textural fidelity.
Our main contributions are as follows.
\begin{itemize}
    \item We propose CLEMENS, a generative refinement framework that leverages complementary inputs for detail-preserving and selective restoration. By combining structural cues with pretrained generative priors, CLEMENS also achieves faithful reconstruction and fine-detail recovery under compound degradations.
    \item We enable two-dimensional controllability over degradation selection and restoration strength through a multi-mode training strategy combined with classifier-free guidance.
    \item We demonstrate competitive performance across diverse restoration benchmarks, achieving state-of-the-art results on multiple reconstruction fidelity and perceptual quality metrics.
\end{itemize}

\section{Related Works}
\label{sec:related_work}

\subsection{All-In-One Image Restoration}
\label{sec:aioir}

All-in-one image restoration (AIOIR) addresses diverse degradation types and severities with a single model. AirNet~\cite{li2022airnet} uses contrastive learning to extract degradation representations that guide blind restoration. PromptIR~\cite{potlapalli2023promptir} uses learnable prompts to encode degradation-specific information and adapt the restoration process. MoCE-IR~\cite{zamfir2025moceir} routes features to experts with different computational costs and receptive fields. AdaIR~\cite{cui2025adair} adaptively separates low- and high-frequency features and modulates them through cross-frequency interactions. BioIR~\cite{cui2025bioir} models the interplay between foveal and peripheral vision to exchange global context and fine spatial details. DACG-IR~\cite{he2026dacgir} combines degradation-aware prompting for attention and output gating with spatial-channel adaptive fusion.

For images with compound degradations, controllable restoration lets users specify which degradations to remove and how strongly to suppress them. OneRestore~\cite{guo2025onerestore} conditions a U-shaped Transformer on degradation embeddings through cross-attention to guide restoration. Building on OneRestore, CURE~\cite{kim2027cure} explicitly supervises the removal of target degradations while preserving non-target degradations and enables continuous strength control by interpolating between identity and degradation-specific embeddings.

\subsection{Diffusion-Based Image Restoration}
\label{sec:controllable_restoration}

\begin{figure*}[t]
    \centering
    \includegraphics[page=1,width=0.95\textwidth,trim=0bp 106bp 0bp 0bp,clip]{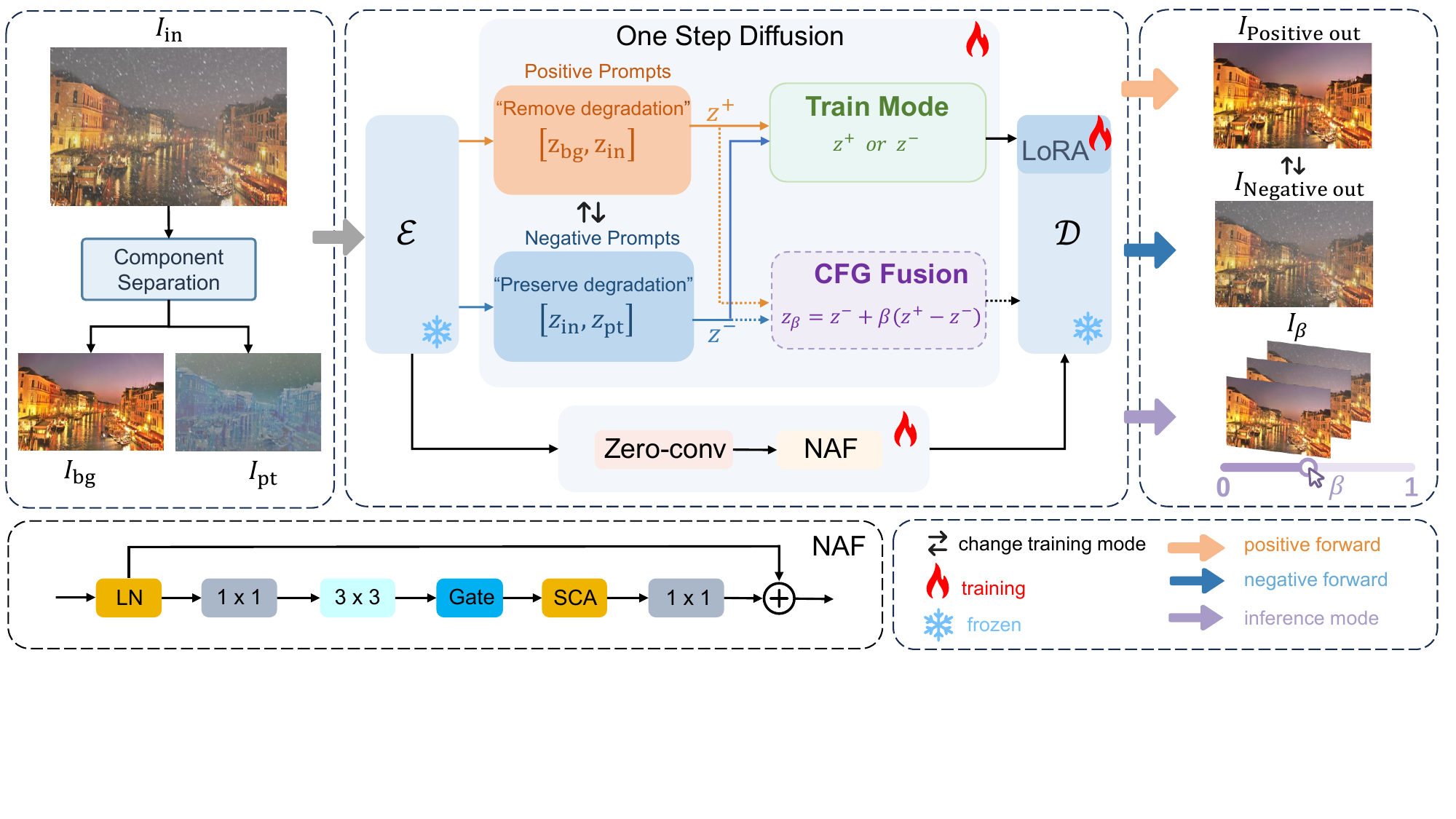}
    \caption{\textbf{Overview of CLEMENS.} A DACG-based module separates the degraded input into a background estimate and a degradation pattern. The diffusion stage uses positive and negative restoration modes with classifier-free guidance to control degradation removal. Gated VAE skip connections with NAF blocks support spatial detail recovery. Flame and snowflake symbols indicate trainable and frozen components, respectively. SCA in NAF block denotes simplified channel attention.}
    \label{fig:framework}
\end{figure*}

Diffusion-based restoration exploits learned generative priors to reconstruct plausible details obscured by severe degradations. StableSR~\cite{wang2024stablesr} conditions a pretrained diffusion model through a time-aware encoder and adjusts the balance between perceptual quality and fidelity through feature fusion. PASD~\cite{yang2024pasd} uses pixel-aware cross-attention to preserve local structures during real-world super-resolution. SeeSR~\cite{wu2024seesr} extracts degradation-aware semantic prompts to guide super-resolution under severe degradations. DiffBIR~\cite{lin2024diffbir} first removes degradations and then uses latent diffusion to regenerate missing details. SUPIR~\cite{yu2024supir} scales up diffusion-based restoration and uses restoration-guided sampling to improve fidelity.
To improve inference efficiency, ResShift~\cite{yue2023resshift} reduces the number of sampling steps by shifting the residual between low- and high-resolution images. OSEDiff~\cite{wu2024osediff} starts from the low-quality input and uses variational score distillation to train a one-step super-resolution model. Difix~\cite{wu2025difix3d}, the restoration model in Difix3D+, uses reference-view guidance to suppress artifacts in rendered novel views in a single diffusion step.

Diffusion-based restoration can also expose direct controls over the output. In nighttime photography, LUCID~\cite{yang2026lucid} uses classifier-free guidance~\cite{ho2022cfg} to enable continuous exposure adjustment and selective control over light sources and their associated artifacts.

\section{Methodology}
\label{sec:method}

\subsection{Overall Framework}
CLEMENS (\cref{fig:framework}) follows a decompose--recompose design that combines component separation, reference-guided diffusion, and gated VAE skip connections. Component separation produces a coarse background estimate and a complementary degradation residual. These components are paired with the original observation as primary and reference inputs to a pretrained one-step diffusion model. Joint self-attention integrates their complementary information to provide structural guidance for reconstruction, while text prompts specify the restoration objective. In parallel, gated VAE skip connections adapt encoder features to the decoder state, complementing the generative prior with spatial details.

\paragraph{Component Separation.}
We first use a restoration backbone \(\mathcal B_\phi\) to obtain a coarse background estimate \(I_\mathrm{bg}\) from the degraded observation \(I_{\mathrm{in}}\), and compute the complementary residual \(I_\mathrm{pt}\):
\begin{equation}
\label{eq:method-separation}
I_\mathrm{bg}=\mathcal B_\phi(I_{\mathrm{in}}),\qquad I_\mathrm{pt}=I_\mathrm{in}-I_\mathrm{bg}.
\end{equation}
For all-in-one restoration, \(\mathcal B_\phi\) can be instantiated with
AIOIR methods such as DACG-IR~\cite{he2026dacgir} or BioIR~\cite{cui2025bioir}.
The background estimate captures coarse scene structure, while the residual retains information suppressed by the backbone, including degradation-related appearance.
These estimates serve as intermediate guidance for selective and strength-controllable diffusion reconstruction, with the original observation providing a reference for preserving non-target degradations.


\paragraph{Component interaction via reference-guided diffusion.}
The separated components provide complementary information for reconstruction. We integrate this information through reference-guided diffusion with joint self-attention between a primary component and a reference component. The primary component provides the reconstruction state, while the reference supplies complementary structural and degradation cues. Both are encoded into latent representations using a shared VAE encoder \(\mathcal E\), yielding \(z_{\mathrm{main}}=\mathcal E(I_{\mathrm{main}})\) and \(z_{\mathrm{ref}}=\mathcal E(I_{\mathrm{ref}})\).

Within the denoising U-Net, joint self-attention allows primary-component features to attend directly to reference tokens across spatial locations. At attention layer \(l\), features from the two components \(\{z_{\text{main}}, z_{\text{ref}}\}\) are stacked as \(F_l\in\mathbb R^{N\times2\times C_l\times H_l\times W_l}\), where \(N\) is the batch size, and \(C_l\), \(H_l\), and \(W_l\) denote the feature channels, height, and width, respectively. A rearrangement operator \(\mathcal R_l\) merges the component and spatial dimensions into a sequence of shape \(N\times(2H_lW_l)\times C_l\):

\begin{equation}
\label{eq:method-view-attention}
\widetilde F_l
=\mathcal R_l^{-1}\!\left(
\operatorname{SelfAttn}\!\left(\mathcal R_l(F_l)\right)
\right).
\end{equation}

The restoration instruction is expressed as a text prompt specifying which degradations to remove and which to preserve. We condition the denoising U-Net on this prompt through the pretrained Stable Diffusion model's text-conditioning pathway~\cite{rombach2022ldm}. Only the predicted primary-component latent is decoded to produce the output image. By combining prompt conditioning with component interaction, the reconstruction can recover scene structure while retaining the non-target degradation appearance specified by the prompt.





\paragraph{Gated VAE skip connections.}
While joint self-attention facilitates primary-reference information interaction, fine spatial details may still be lost during VAE latent compression. Following Difix~\cite{wu2025difix3d}, we use VAE encoder--decoder skip connections to transfer spatial information directly to the decoder. However, these features may also carry unwanted information that interferes with reconstruction. To mitigate this interference while retaining useful details, we augment the direct skip with a NAF refinement branch whose correction is gated by the decoder state. At each decoder scale, the combined features are injected before upsampling:
\begin{equation}
\label{eq:method-detail-update}
\begin{aligned}
h_{l+1}&=\operatorname{UpBlock}_l\!\left(h_l+q_l+a_l\,m_l\odot\mathcal N_l(q_l)\right),\\
m_l&=2\sigma\!\left(G_l([h_l,q_l])\right)-1.
\end{aligned}
\end{equation}

Here, \(h_l\) is the primary-component decoder feature, and \(q_l\) is the corresponding encoder feature projected to match the channel dimension of \(h_l\). The direct skip \(q_l\) retains spatial information, while the Nonlinear Activation Free (NAF)-style block \(\mathcal N_l\)~\cite{chen2022nafnet} learns a correction for detail recovery. The learnable weight \(a_l\) controls the correction strength, and the gate \(m_l\) modulates its contribution to reduce interference from unwanted skip information. After element-wise modulation (\(\odot\)), the correction is added alongside the direct skip, and \(\operatorname{UpBlock}_l\) upsamples the combined feature. Specifically, \(m_l\) is predicted jointly from encoder and decoder features by the convolutional network \(G_l\) using a sigmoid function \(\sigma\). Zero-initializing the final layer of \(G_l\) preserves the direct-skip behavior at initialization. 

Together, component-guided diffusion and adaptive skip refinement support scene reconstruction with preserved spatial detail, forming the basis for selective and strength-controllable restoration.






\begin{table}[!t]
    \centering
    \caption{Positive and negative training configurations.}
    \label{tab:method-modes}
    \footnotesize
    \setlength{\tabcolsep}{3pt}
    \renewcommand{\arraystretch}{1.15}
    \begin{tabular*}{\columnwidth}{@{}l@{\extracolsep{\fill}}lll@{}}
        \toprule
        Mode & Views (Main, Ref) & Prompt & Target \\
        \midrule
        Positive ($+$) & $(I_\mathrm{bg},I_{\mathrm{in}})$ & Remove $\mathcal T$, keep $\mathcal D\setminus\mathcal T$ & $I_{\mathcal D\setminus\mathcal T}$ \\
        Negative ($-$) & $(I_{\mathrm{in}},I_{\mathrm{pt}})$ & Preserve $\mathcal D$ & $I_{\mathrm{in}}$ \\
        \bottomrule
    \end{tabular*}
\end{table}
\vspace{-2mm}

\subsection{Training and Inference Strategy}
To enable selective restoration with continuous strength control, we use multi-mode training to teach a shared reconstruction model both instructed degradation removal and observation preservation. Text prompts specify which degradations to remove, while classifier-free guidance (CFG)~\cite{ho2022cfg} between the learned preservation and removal modes adjusts their removal strength at inference.

To describe the removal and preservation objectives, let \(\mathcal D\) denote the set of degradation types present in the input, and \(\mathcal T\subseteq\mathcal D\) the subset selected for removal. The corresponding target image, denoted by \(I_{\mathcal D\setminus\mathcal T}\), preserves the same scene content and contains only the degradations in \(\mathcal D\setminus\mathcal T\). For example, for an input containing rain and haze, \(\mathcal D=\{\text{rain},\text{haze}\}\) and \(\mathcal T=\{\text{rain}\}\) yield a haze-only target image, where rain is removed while haze is preserved.


\begin{table*}[t]
    \centering
    \caption{\textbf{Quantitative comparison on WeatherBench.} Best and second-best results are shown in bold and underlined, respectively.}
    \label{tab:weatherbench}
    \begingroup
    \small
    \setlength{\tabcolsep}{4pt}
    \renewcommand{\arraystretch}{1.05}
    \begin{tabular*}{\textwidth}{@{\extracolsep{\fill}}lcccccccc@{}}
        \toprule
        Method & \multicolumn{2}{c}{Dehazing} & \multicolumn{2}{c}{Deraining} & \multicolumn{2}{c}{Desnowing} & \multicolumn{2}{c}{Average} \\
        \cmidrule(lr){2-3}\cmidrule(lr){4-5}\cmidrule(lr){6-7}\cmidrule(lr){8-9}
        & PSNR$\uparrow$ & SSIM$\uparrow$ & PSNR$\uparrow$ & SSIM$\uparrow$ & PSNR$\uparrow$ & SSIM$\uparrow$ & PSNR$\uparrow$ & SSIM$\uparrow$ \\
        \midrule
        NeRD-Rain~\cite{chen2024nerdrain} & 21.52 & 0.718 & 35.74 & 0.950 & 28.87 & 0.851 & 28.71 & 0.840 \\
        MPRNet~\cite{zamir2021mprnet} & 23.27 & 0.739 & 36.14 & 0.954 & 29.18 & 0.860 & 29.53 & 0.851 \\
        Restormer~\cite{zamir2022restormer} & 19.30 & 0.687 & 34.49 & 0.945 & 27.95 & 0.836 & 27.25 & 0.823 \\
        AirNet~\cite{li2022airnet} & 20.94 & 0.705 & 33.59 & 0.942 & 22.06 & 0.780 & 25.53 & 0.809 \\
        PromptIR~\cite{potlapalli2023promptir} & 21.11 & 0.713 & 34.54 & 0.944 & 27.93 & 0.836 & 27.86 & 0.831 \\
        DiffUIR~\cite{zheng2024diffuir} & 22.74 & 0.744 & 35.93 & 0.955 & 29.50 & \underline{0.870} & 29.39 & 0.856 \\
        AdaIR~\cite{cui2025adair} & 23.08 & 0.731 & 34.87 & 0.946 & 28.44 & 0.837 & 28.80 & 0.838 \\
        ExDA~\cite{ren2026exda} & 23.74 & 0.739 & 35.86 & 0.946 & 29.42 & 0.868 & 29.68 & 0.851 \\
        UMWIR-Net~\cite{lei2026umwirnet} & \underline{25.09} & \underline{0.761} & 37.17 & 0.958 & 29.90 & 0.864 & 30.72 & 0.861 \\
        DACG~\cite{he2026dacgir} & 25.05 & \underline{0.761} & \underline{37.81} & \underline{0.964} & \underline{30.14} & 0.868 & \underline{31.00} & \underline{0.864} \\
        \midrule
        \textbf{CLEMENS (Ours)} & \textbf{27.59} & \textbf{0.794} & \textbf{39.01} & \textbf{0.968} & \textbf{31.14} & \textbf{0.891} & \textbf{32.58} & \textbf{0.884} \\
        \bottomrule
    \end{tabular*}
    \endgroup
\end{table*}
\begin{table*}[t]
    \centering
    \caption{\textbf{Quantitative comparison on CDD-11.} The best and second-best results are shown in bold and underlined, respectively.}
    \label{tab:cdd11}
    \begingroup
    \small
    \setlength{\tabcolsep}{4pt}
    \renewcommand{\arraystretch}{1.05}
    \begin{tabular*}{\textwidth}{@{\extracolsep{\fill}}lccccccc@{}}
        \toprule
        Method & PSNR$\uparrow$ & SSIM$\uparrow$ & LPIPS$\downarrow$ & DISTS$\downarrow$ & MUSIQ$\uparrow$ & CLIP-IQA$\uparrow$ & MANIQA$\uparrow$ \\
        \midrule
        AirNet~\cite{li2022airnet} & 23.75 & 0.8140 & 0.2117 & 0.1493 & 64.32 & 0.6103 & 0.5506 \\
        WeatherDiff~\cite{ozdenizci2023weatherdiff} & 22.49 & 0.7985 & 0.1933 & 0.1324 & 65.93 & 0.4635 & 0.6038 \\
        PromptIR~\cite{potlapalli2023promptir} & 25.90 & 0.8499 & 0.1600 & 0.1171 & 65.91 & 0.6340 & 0.5814 \\
        MoCE-IR-S~\cite{zamfir2025moceir} & 29.04 & 0.8829 & 0.1180 & 0.0846 & 68.69 & 0.6240 & 0.6262 \\
        DACG~\cite{he2026dacgir} & \textbf{30.71} & \textbf{0.8923} & 0.1050 & 0.0734 & \underline{69.24} & 0.6407 & \underline{0.6379} \\
        OneRestore~\cite{guo2025onerestore} & 28.72 & 0.8821 & \underline{0.0893} & \underline{0.0705} & 68.62 & \underline{0.6914} & 0.6342 \\
        \midrule
        \textbf{CLEMENS (Ours)} & \underline{29.96} & \underline{0.8861} & \textbf{0.0706} & \textbf{0.0497} & \textbf{70.60} & \textbf{0.7138} & \textbf{0.6623} \\
        \bottomrule
    \end{tabular*}
    \endgroup
\end{table*}

\paragraph{Multi-mode training.}
To establish removal and preservation endpoints for strength control, we train a shared reconstruction model in the positive and negative modes summarized in Tab.~\ref{tab:method-modes}. In the positive mode, the coarse background \(I_\mathrm{bg}\) is the primary input providing a structural starting point, while the original observation \(I_{\mathrm{in}}\) serves as the reference for retaining non-target appearance. The prompt specifies removal of \(\mathcal T\) and preservation of \(\mathcal D\setminus\mathcal T\), with supervision from the selective target image \(I_{\mathcal D\setminus\mathcal T}\). In the negative mode, \(I_{\mathrm{in}}\) serves as both the primary input and the supervision target, while the degradation residual \(I_\mathrm{pt}\) supplies reference cues for preserving the observed appearance under a prompt to preserve \(\mathcal D\).

Each training sample uses the negative mode with probability \(p_{\mathrm{neg}}\) and the positive mode otherwise, following the configurations in Tab.~\ref{tab:method-modes}. This sampling balances preservation and removal training within the shared model, using the loss:
\begin{equation}
\label{eq:method-training-loss}
\mathcal L=\lambda_1\|I_{\mathrm{out}}-I_{\mathrm{tgt}}\|_2^2+\lambda_2\operatorname{LPIPS}(I_{\mathrm{out}},I_{\mathrm{tgt}}).
\end{equation}
Here, \(I_{\mathrm{out}}\) and \(I_{\mathrm{tgt}}\) are the prediction and target image for the sampled configuration; \(\lambda_1\) and \(\lambda_2\) weight the reconstruction and perceptual losses. Joint training establishes the preservation and removal endpoints for CFG-based strength control.

\paragraph{CFG-based inference.}
At inference, the positive and negative configurations yield primary-component latent predictions \(\bar z^+\) and \(\bar z^-\), together with encoder skip features \(s_l^+\) and \(s_l^-\) at each scale \(l\). To control the strength of the selected degradations, we linearly combine both the latent predictions and encoder skip features using the same guidance weight \(\beta\):
\begin{equation}
\label{eq:method-guided-decoding}
\begin{aligned}
\bar z_\beta&=(1-\beta)\bar z^-+\beta\bar z^+,\\
s_{l,\beta}&=(1-\beta)s_l^-+\beta s_l^+.
\end{aligned}
\end{equation}

The combined encoder feature is projected as \(q_l=\operatorname{Proj}_l(s_{l,\beta})\), where \(\operatorname{Proj}_l\) aligns its channel dimension with the decoder feature \(h_l\). The decoder then reconstructs the output using the guided latent and the gated skip updates in Eq.~\ref{eq:method-detail-update}. Setting \(\beta=0\) or \(\beta=1\) yields the learned preservation or selective-removal output, respectively. Together, text prompts and \(\beta\) enable selective and strength-controllable restoration by specifying which degradations to modify and how strongly. This control extends beyond the interval \(\beta\in[0,1]\) between preservation and removal. Negative \(\beta\) values can enhance the selected degradations, as illustrated in Fig.~\ref{fig:teaser}, demonstrating that the learned control direction also supports extrapolation.

\begin{figure*}[t]
    \centering
    \includegraphics[width=\textwidth]{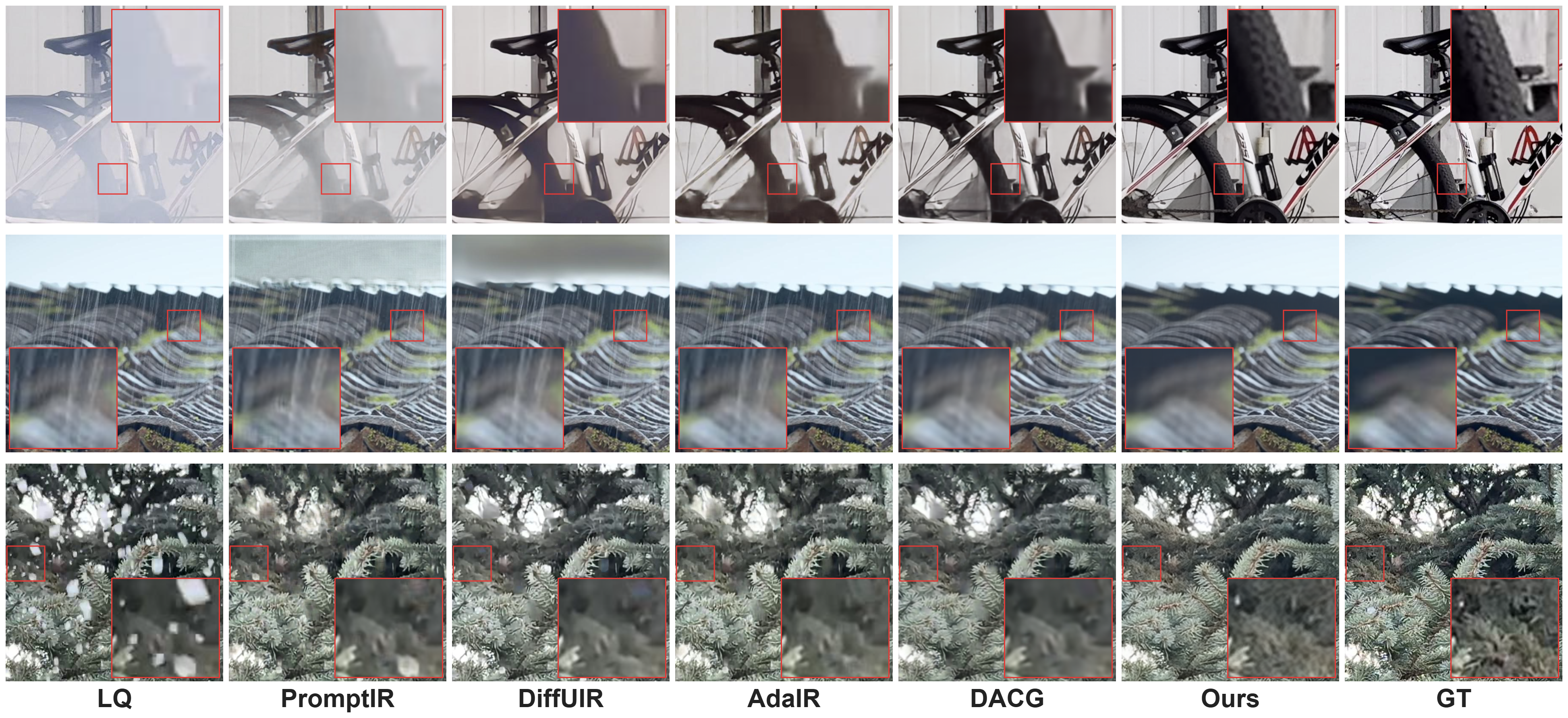}
    \caption{\textbf{Qualitative comparisons on WeatherBench dataset.} Red boxes indicate zoomed-in regions for detailed comparison}
    \label{fig:weatherbench-qualitative}
\end{figure*}

\begin{figure}[t]
    \centering
    \includegraphics[width=\linewidth]{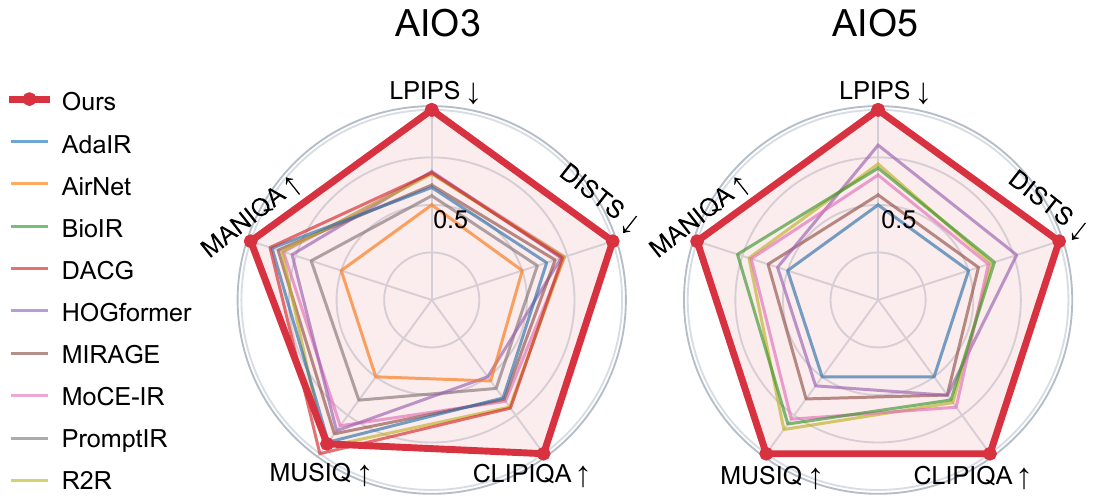}
    \caption{\textbf{Perceptual quality comparison} on AIO3 (left) and AIO5 (right). Metrics are oriented and normalized for visualization, with larger radii indicating better relative performance.}
    \label{fig:aio3-aio5-perceptual}
    \vspace{-2mm}
\end{figure}

\section{Experiments}
\label{sec:experiments}
\subsection{Implementation Details}
\label{sec:training-details}
We evaluate on WeatherBench~\cite{guan2025weatherbench}, CDD-11~\cite{guo2025onerestore}, the AIO3~\cite{li2022airnet,potlapalli2023promptir} and AIO5~\cite{zhang2023ingredient,conde2024instructir} all-in-one settings, and CCDD-11~\cite{kim2027cure}. The first-stage separator is kept frozen: DACG-IR~\cite{he2026dacgir} on WeatherBench, CDD-11, and CCDD-11, and BioIR-3D/5D~\cite{cui2025bioir} on AIO3/AIO5. We train only the second stage: a one-step diffusion module~\cite{wu2025difix3d} initialized from pretrained SD-Turbo~\cite{sauer2025add} weights, then its gated skip branch with the module frozen. Training uses a single A800 (80\,GB), BF16, batch size 4, and AdamW ($5\times10^{-6}$ for diffusion, $10^{-4}$ for skip), with native $512\times512$ inputs on WeatherBench and center crops after resizing the shorter side to 512 elsewhere. The diffusion module is trained for 100k steps on WeatherBench and 90k steps on CCDD-11, with 20k and 40k skip-branch steps, respectively. On CDD-11, we fine-tune the gated skip branch for 60k steps with the diffusion module frozen at its 120k-step CDD-11 checkpoint.

\begin{figure*}[t]
    \centering
    \includegraphics[width=\textwidth]{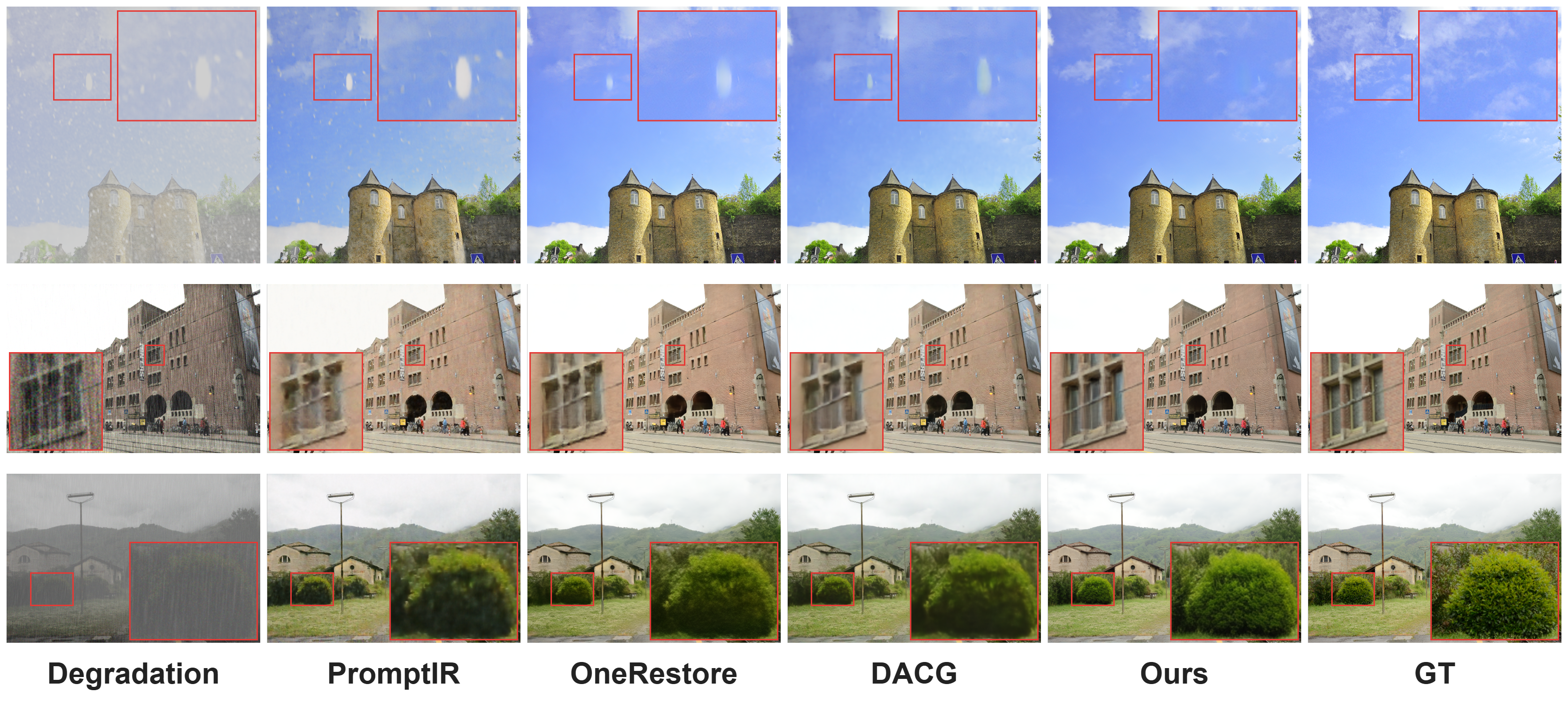}
    \caption{\textbf{Qualitative comparisons on the CDD-11 dataset.} Red boxes indicate zoomed-in regions for detailed comparison. Some images are cropped for clearer presentation.}
    \label{fig:cdd11-qualitative}
\end{figure*}

\begin{figure}[t]
    \centering
    \includegraphics[
        width=\linewidth,
        trim=0pt 20pt 0pt 0pt,
        clip
    ]{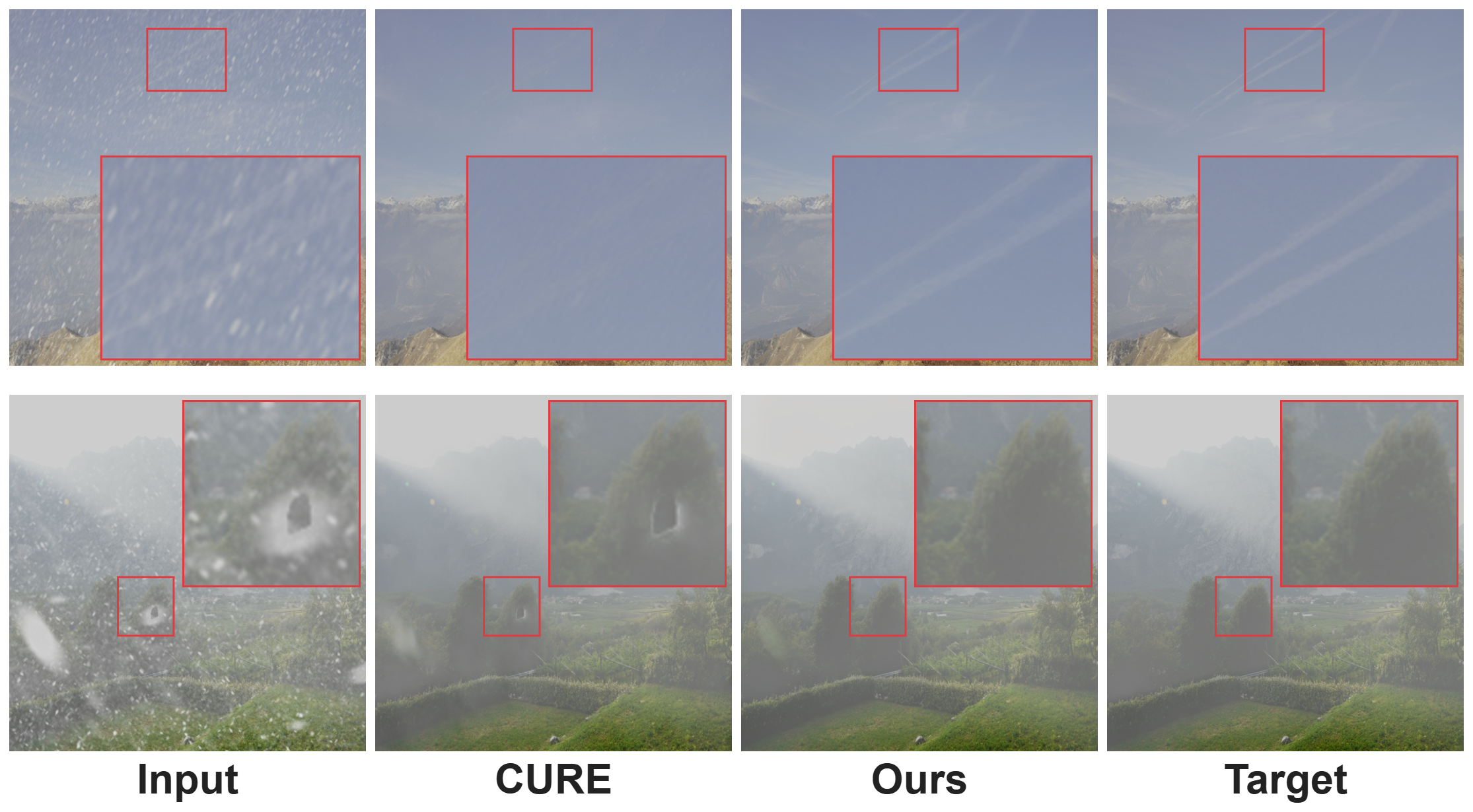}
    \caption{\textbf{Selective degradation removal on CCDD-11 dataset.}}
    \label{fig:selective-restoration}
\end{figure}

\subsection{Quantitative Results}
\label{sec:quantitative-result}
We assess restoration quality on CDD-11, the AIO3/AIO5 settings, and the real-world WeatherBench benchmark. Fidelity is measured by PSNR and SSIM; perceptual quality by the full-reference LPIPS~\cite{zhang2018lpips} and DISTS~\cite{ding2022dists} and the no-reference CLIP-IQA~\cite{wang2023clipiqa}, MUSIQ~\cite{ke2021musiq}, and MANIQA~\cite{yang2022maniqa}. LPIPS uses the AlexNet backbone, and MANIQA uses PIPAL weights.

\noindent\textbf{CDD-11 and AIO3/AIO5.} On CDD-11 (Table~\ref{tab:cdd11}), DACG achieves good fidelity, but its perceptual scores are less competitive, reflecting the oversmoothing of pixel-wise regression when compound degradations heavily obscure texture. CLEMENS balances the two: it attains the best perceptual quality on all five metrics, including the no-reference CLIP-IQA and MUSIQ, while keeping fidelity competitive, second only to DACG by a small margin. The perceptual strength indicates that the generative prior reconstructs plausible texture rather than averaging it out, and the no-reference lead shows the outputs look natural independent of ground-truth statistics; the retained fidelity shows the structural reference and gated skips anchor the generation to the observation. The same balance carries to the AIO3 and AIO5 settings, which combine three and five degradation types, where CLEMENS again shows a favorable perceptual profile (Fig.~\ref{fig:aio3-aio5-perceptual}).

\noindent\textbf{WeatherBench.} On the real-world WeatherBench benchmark, CLEMENS achieves the best PSNR and SSIM on all three tasks (Table~\ref{tab:weatherbench}), with a clear margin over the strongest baselines, including DACG, our first-stage separator; the gain over DACG shows that the diffusion recomposition refines the coarse estimate rather than inheriting it. The perceptual quality also improves clearly, as evidenced by the qualitative comparisons in Fig.~\ref{fig:weatherbench-qualitative}. Achieving both fidelity and perceptual gains on real-world photographs demonstrates the strong generalization of the proposed design.




\subsection{Qualitative Results}
\label{sec:visual-result}
We verify the quantitative findings visually along three dimensions: compound degradations (CDD-11), diverse single degradations (AIO5), and real-world weather (WeatherBench). Across them, baselines tend to either leave residual degradation or smooth away fine texture, while CLEMENS removes the degradation and reconstructs texture faithful to the references.

\noindent\textbf{CDD-11.} Fig.~\ref{fig:cdd11-qualitative} shows three compound cases. The sky crop suffers from haze and snow together; CLEMENS removes the snow specks while preserving the cloud texture as much as possible, whereas PromptIR leaves obvious specks and OneRestore and DACG leave faint ones. In the building crop, CLEMENS restores the window dividers and brick joints where the baselines produce smeared patches. In the hedge crop, CLEMENS recovers individual foliage texture instead of the blurred green blobs of the regression baselines. Together, these crops show that the generative prior reconstructs plausible detail anchored to the observation.

\begin{figure*}[t]
    \centering
    \includegraphics[width=0.95\textwidth]{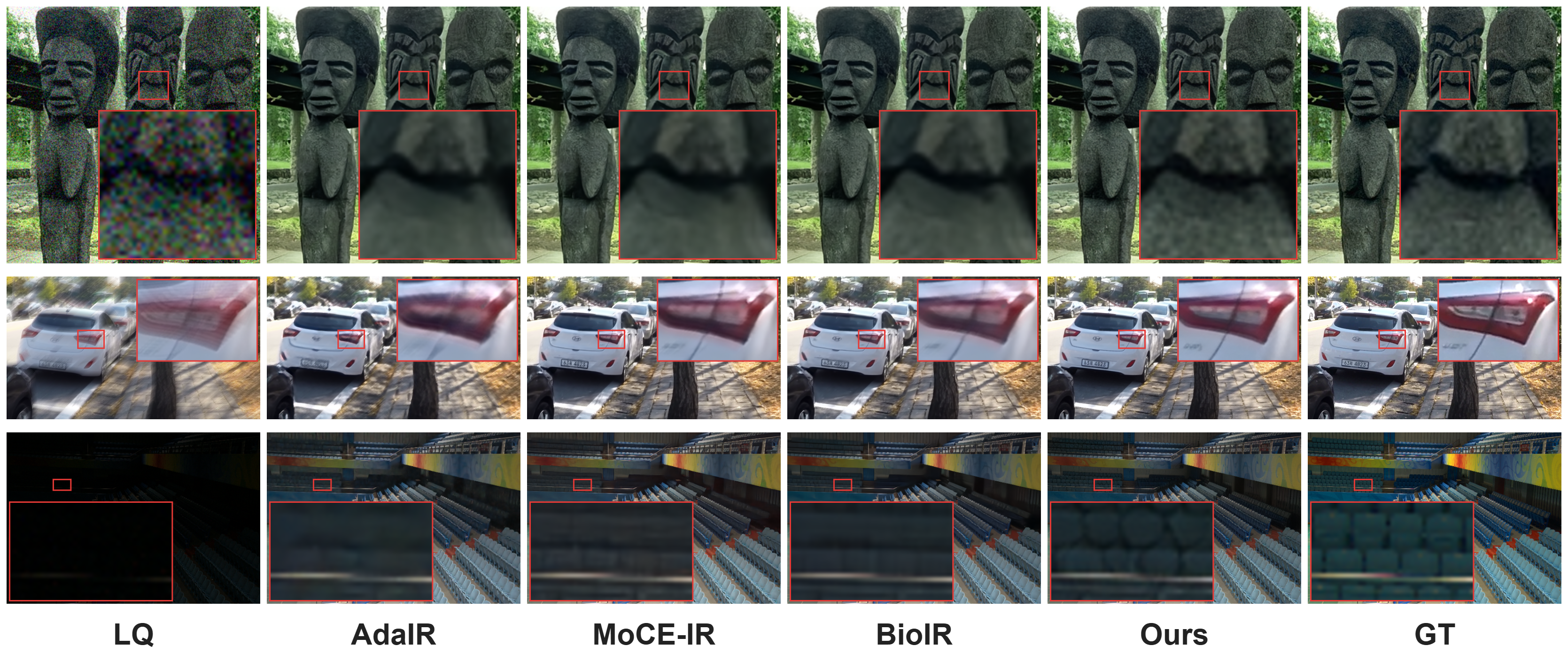}
    \caption{\textbf{Qualitative comparisons in the AIO5 setting.} Red boxes indicate zoomed-in regions for detailed comparison. Some images are cropped for clearer presentation.}
    \label{fig:aio5-qualitative}
\end{figure*}

\noindent\textbf{AIO5.} Fig.~\ref{fig:aio5-qualitative} turns to single-degradation cases of noise, blur, and low light, extending the type coverage beyond CDD-11. Under noise, CLEMENS recovers the wood grain and the carved face of the statue, whereas AdaIR, MoCE-IR, and BioIR leave the surface smooth. Under blur, CLEMENS yields a sharper taillight than the baselines. Under low light, CLEMENS reveals the repeated seat edges in the dark stand, where the baselines, including our frozen separator BioIR, remain dark and smooth. Across these degradation types, CLEMENS not only inherits the all-in-one capability of the frozen separator but also improves upon it, consistent with the refinement reported in Sec.~\ref{sec:quantitative-result}.

\begin{table}[t]
    \centering
    \caption{\textbf{Selective degradation removal on CCDD-11.}}
    \label{tab:selective-ccdd11}
    \small
    \setlength{\tabcolsep}{3pt}
    \renewcommand{\arraystretch}{0.95}
    \begin{tabular*}{\linewidth}{@{\extracolsep{\fill}}lccc@{}}
        \toprule
        Method & CLIP-IQA $\uparrow$ & MUSIQ $\uparrow$ & LIQE $\uparrow$ \\
        \midrule
        CURE & 0.5465 & 58.68 & 2.734 \\
        CLEMENS (Ours) & \textbf{0.6088} & \textbf{63.09} & \textbf{3.189} \\
        \bottomrule
    \end{tabular*}
\end{table}

\noindent\textbf{WeatherBench.} Fig.~\ref{fig:weatherbench-qualitative} shows real haze, rain, and snow cases. In the haze case, CLEMENS recovers the knobby tire tread and the frame contrast closest to the reference, while the baselines remain washed out or smooth. In the rain case, CLEMENS clears the residual streaks from the roof-tile ridges that PromptIR and DiffUIR still leave. In the snow case, CLEMENS restores the conifer needle texture without snow specks, where AdaIR and DACG oversmooth the foliage. Real weather is more complex than the synthetic degradations above, and the baselines degrade markedly on it. CLEMENS leverages the generative prior to keep a clear advantage in both fidelity and perceptual quality, generalizing better than the baselines.

\begin{figure}[t]
    \centering
    \includegraphics[width=\linewidth, trim=0pt 20pt 0pt 0pt,clip]{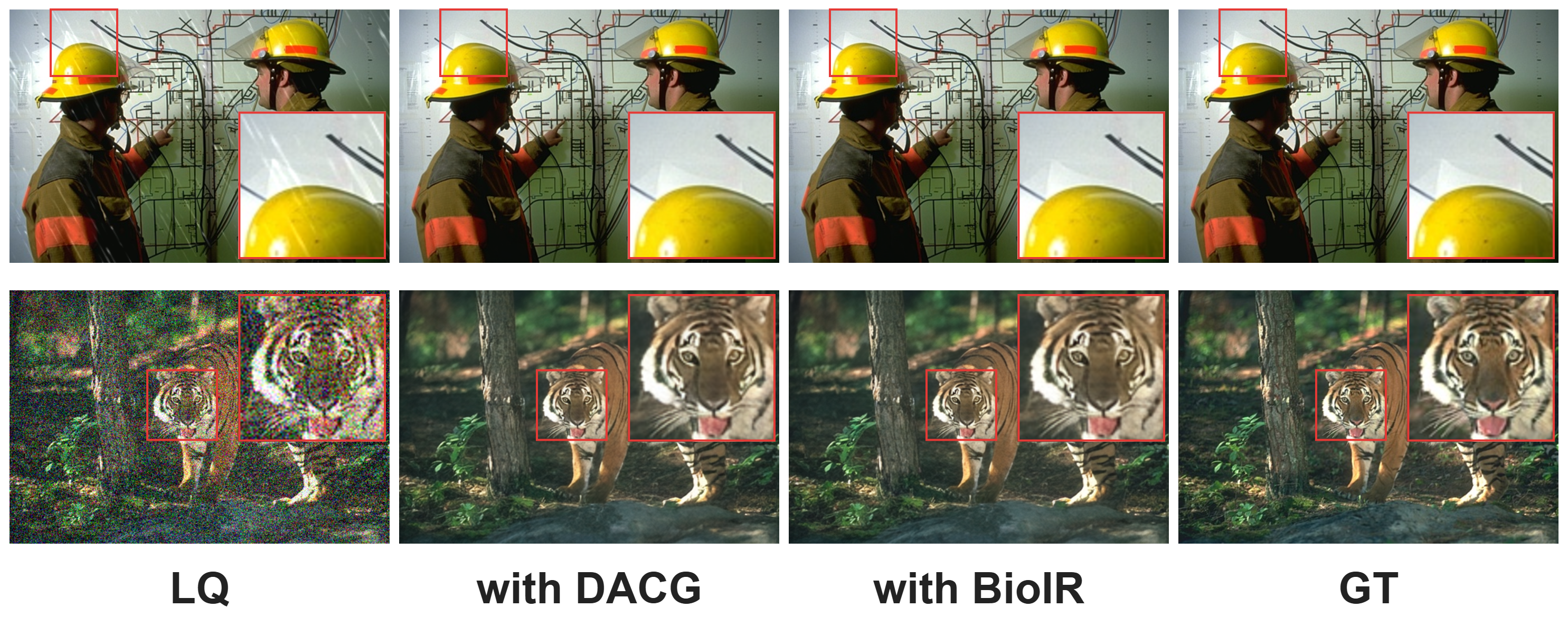}
    \caption{\textbf{CLEMENS outputs with different separators on AIO3.}}
    \label{fig:ablation}
    \vspace{0mm}
    \begingroup
    \captionsetup{position=top,skip=0pt,hypcap=false}
    \captionof{table}{\textbf{Ablation study on AIO3.}}
    \label{tab:ablation}
    \footnotesize
    \setlength{\tabcolsep}{3pt}
    \renewcommand{\arraystretch}{1.1}
    \resizebox{\columnwidth}{!}{
    \begin{tabular}{@{}llccccc@{}}
        \toprule
        Separator & Skip & PSNR$\uparrow$ & SSIM$\uparrow$ & LPIPS$\downarrow$ & DISTS$\downarrow$ & CLIP-IQA$\uparrow$ \\
        \midrule
        BioIR-3D & Plain & 31.92 & 0.9116 & 0.0481 & 0.0503 & 0.6874 \\
        DACG-IR & Gated NAF & 32.32 & 0.9143 & 0.0468 & 0.0501 & \textbf{0.6972} \\
        \midrule
        BioIR-3D & Gated NAF & \textbf{32.50} & \textbf{0.9154} & \textbf{0.0462} & \textbf{0.0485} & 0.6958 \\
        \bottomrule
    \end{tabular}
    }\par
    \endgroup
\end{figure}

\subsection{Controllable and Selective Restoration}
\label{sec:selective-evaluation}
\noindent\textbf{Selective removal.} As shown in Fig.~\ref{fig:teaser} (top), a single compound input yields complementary outputs: removing snow while preserving haze, or removing haze while preserving snow, with scene detail retained in both. Fig.~\ref{fig:selective-restoration} provides further examples on CCDD-11~\cite{kim2027cure} and compares with CURE: CURE either erases non-target appearance (the faint lines, upper crop) or leaves residual snow as a bright ring (lower crop), whereas CLEMENS removes only the snow and preserves the non-target haze and lines, matching the selective target. Tab.~\ref{tab:selective-ccdd11} reports perceptual image quality scores CLIP-IQA, MUSIQ and LIQE~\cite{zhang2023liqe} on CCDD-11.

\noindent\textbf{Strength control.} Fig.~\ref{fig:teaser} (bottom) combines selective removal with continuous strength control. One sequence varies haze removal while preserving snow, and the other varies snow removal while preserving haze. For the selected degradation, negative $\beta$ values amplify it, $\beta=0$ preserves it, and $\beta=1$ removes it fully.

\raggedbottom 
CLEMENS thus shifts restoration from recovering a single fully-clean target to composing the photographer's intended appearance: the balance of recovered visibility and retained atmosphere becomes a continuous, user-specified control that one model realizes.

\subsection{Ablation Study}
\label{sec:ablation}
On AIO3, we evaluate the gated NAF skip and the choice of first-stage separator (Tab.~\ref{tab:ablation}). Compared with plain VAE skips, the gated NAF skip improves all five metrics, indicating better reconstruction fidelity and perceptual quality. Replacing the default BioIR-3D separator with DACG-IR yields comparable results, supporting the compatibility with different restoration backbones. Fig.~\ref{fig:ablation} shows CLEMENS outputs using both separators on deraining (top) and denoising (bottom), illustrating similar restoration quality.


\section{Discussion and Conclusion}
\vspace{-2mm}
\label{sec:conclusion}
The selectivity and continuous control demonstrated here suggest a broader role for restoration: degradations are no longer only errors to eliminate but appearance elements the photographer can keep, attenuate, or emphasize, moving restoration from estimating a unique clean image toward executing the photographer's intent about visibility and atmosphere.
CLEMENS shows that a single controllable model can restore multi-degradation images with high fidelity and perceptual quality while giving the photographer continuous, fine-grained control over removal strength.

\raggedbottom
{\small
\setlength{\bibsep}{1pt}
\bibliographystyle{ieeenat_fullname}
\bibliography{main}
}
\clearpage
\renewcommand{\thesection}{S\arabic{section}}
\onecolumn
\setcounter{section}{0}
\renewcommand{\theHsection}{supplementary.\arabic{section}}
\begin{center}
    {\Large\bfseries \thetitle\par}
    \vspace{0.5em}
    {\Large Supplementary Material\par}
\end{center}

\section{Additional Qualitative Results on WeatherBench}
Figure~\ref{fig:supp-weatherbench} compares CLEMENS with PromptIR~\cite{potlapalli2023promptir}, DiffUIR~\cite{zheng2024diffuir}, and DACG~\cite{he2026dacgir} on three weather restoration tasks. The insets highlight both extended edges, such as the window frame, and small artifacts that are easy to miss at the scale of the full image.

\par\medskip\noindent\begin{minipage}{\linewidth}
    \centering
    \includegraphics[width=0.84\linewidth]{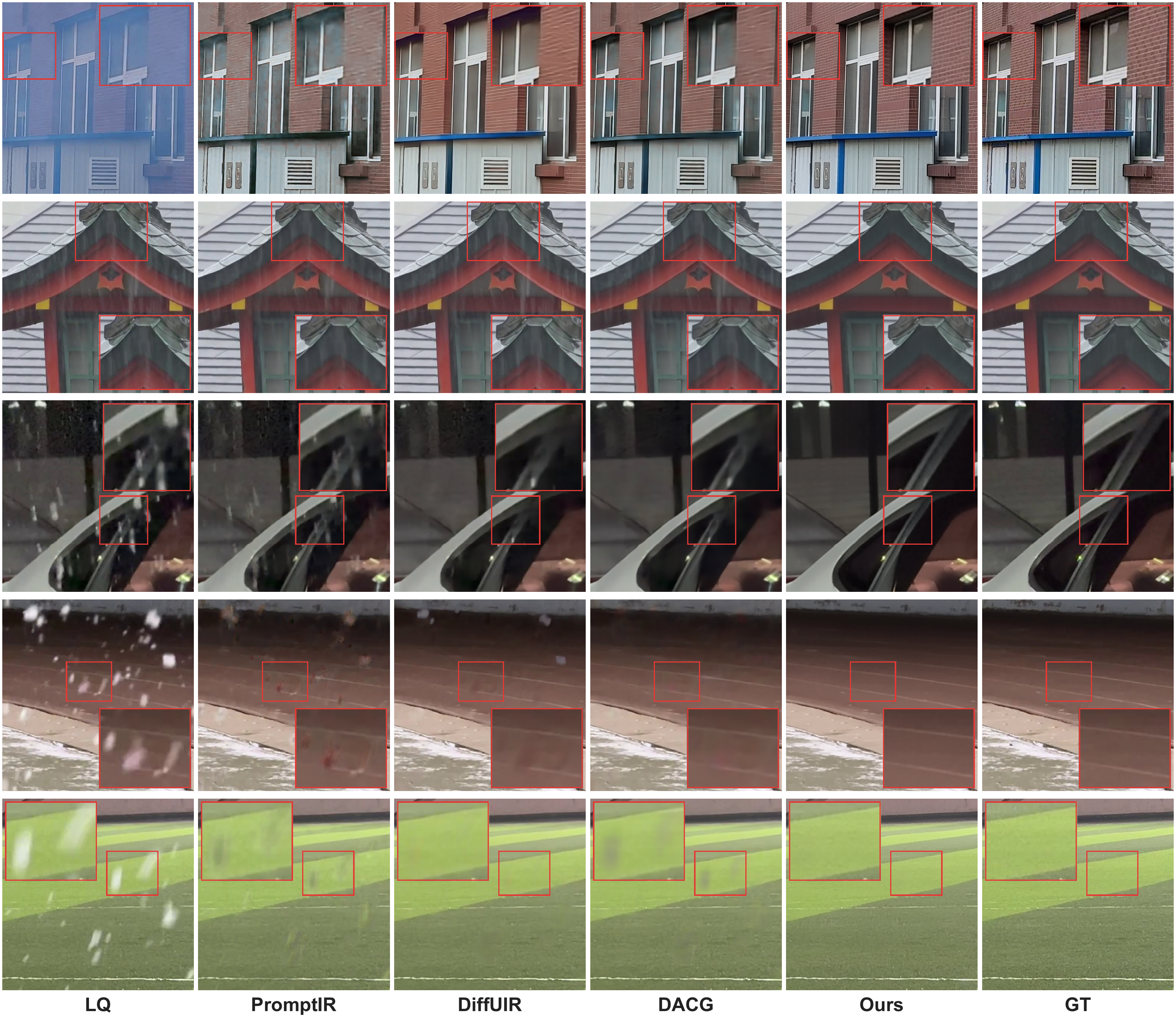}
    \captionof{figure}{\textbf{Additional qualitative comparisons on WeatherBench.} The rows show dehazing, deraining, and three desnowing examples, from top to bottom. Red boxes indicate the regions enlarged in the insets.}
    \label{fig:supp-weatherbench}
\end{minipage}\par\medskip

\paragraph{Haze and rain.}
In the first row, haze obscures the boundary between the white window frame and the brick wall. CLEMENS effectively removes the haze, revealing clearer brick textures and better-defined structural details. In the second row, faint vertical streaks remain across the red gable in the PromptIR and DiffUIR results. The CLEMENS crop shows a more uniform red surface while retaining the dark trim along the roof.

\paragraph{Snow.}
The last three rows show snow against a car window, a running track, and grass. In the car-window crop, CLEMENS removes the bright flecks along the dark diagonal trim while preserving its outline. On the track and grass, faint patches remain in the DACG crops at the locations of the original flakes. These patches are less visible in the CLEMENS results.

\newpage
\section{Additional Qualitative Results on CDD-11}
Figure~\ref{fig:supp-cdd11} compares restoration under combined degradations. The three crops illustrate challenges in recovering a partially obscured subject, removing an isolated bright spot, and preserving a narrow structural edge.

\par\medskip\noindent\begin{minipage}{\linewidth}
    \centering
    \includegraphics[width=\linewidth]{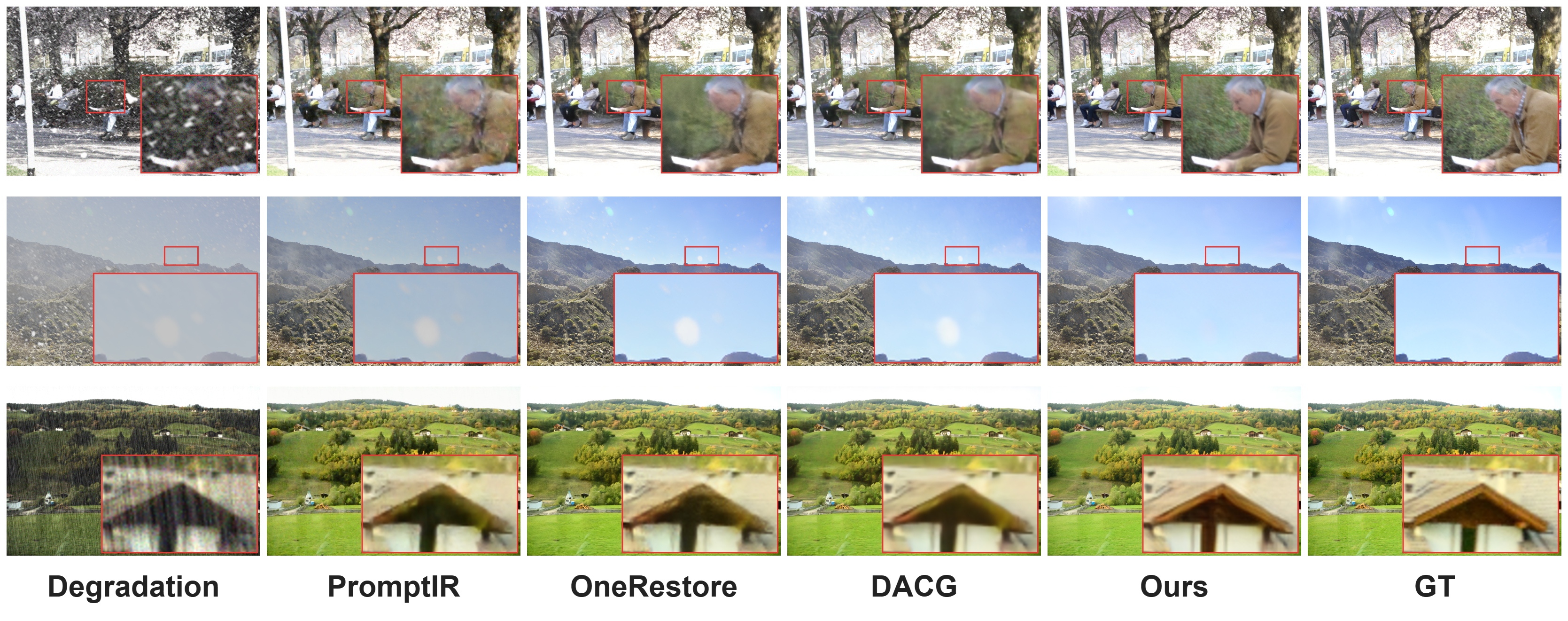}
    \captionof{figure}{\textbf{Additional qualitative comparisons on CDD-11.} The insets enlarge the seated figure (top), the sky above the ridge (middle), and the roof gable (bottom). GT denotes the ground truth.}
    \label{fig:supp-cdd11}
\end{minipage}\par\medskip

In the top row, the face and coat collar blend together in the DACG crop. CLEMENS separates their outlines more clearly. In the middle row, PromptIR~\cite{potlapalli2023promptir}, OneRestore~\cite{guo2025onerestore}, and DACG~\cite{he2026dacgir} retain a bright circular spot just above the ridge. CLEMENS suppresses the spot while keeping the ridge silhouette visible. In the bottom row, the two sloping edges of the wooden gable and its central post are more distinct in the CLEMENS crop than in the DACG crop.

\section{Quantitative Results on AIO3 and AIO5}
\label{sec:supp-aio}

We report PSNR and SSIM~\cite{wang2004ssim} for fidelity, and LPIPS~\cite{zhang2018lpips}, DISTS~\cite{ding2022dists}, MUSIQ~\cite{ke2021musiq}, CLIP-IQA~\cite{wang2023clipiqa}, and MANIQA~\cite{yang2022maniqa} for perceptual quality.
\paragraph{AIO3.}
CLEMENS achieves the lowest LPIPS and DISTS in Table~\ref{tab:aio3-comparison}, reducing them from 0.0597 and 0.0629 for DOD to 0.0462 and 0.0485. It also ranks first on CLIP-IQA and MANIQA. MIRAGE achieves the highest PSNR, while DACG achieves the highest SSIM.

\par\medskip\noindent\begin{minipage}{\linewidth}
\centering
\captionof{table}{\textbf{Quantitative comparison on AIO3.} The best and second-best results are shown in bold and underlined, respectively.}
\label{tab:aio3-comparison}
\begingroup
\small
\setlength{\tabcolsep}{4pt}
\begin{tabular*}{\textwidth}{@{\extracolsep{\fill}}lccccccc@{}}
\toprule
Method & PSNR$\uparrow$ & SSIM$\uparrow$ & LPIPS$\downarrow$ & DISTS$\downarrow$ & MUSIQ$\uparrow$ & CLIP-IQA$\uparrow$ & MANIQA$\uparrow$ \\
\midrule
AirNet~\cite{li2022airnet} & 31.17 & 0.9089 & 0.0879 & 0.0928 & 68.90 & 0.6465 & 0.6815 \\
PromptIR~\cite{potlapalli2023promptir} & 32.26 & 0.9146 & 0.0839 & 0.0857 & 69.05 & 0.6517 & 0.6884 \\
AdaIR~\cite{cui2025adair} & 32.68 & 0.9180 & 0.0803 & 0.0813 & 69.32 & 0.6584 & 0.6973 \\
MoCE-IR~\cite{zamfir2025moceir} & \underline{32.78} & 0.9189 & 0.0739 & 0.0728 & 69.21 & 0.6607 & 0.6947 \\
DACG~\cite{he2026dacgir} & \underline{32.78} & \textbf{0.9200} & 0.0740 & 0.0738 & 69.39 & 0.6654 & 0.6978 \\
DOD~\cite{tang2026dod} & 31.40 & 0.9150 & \underline{0.0597} & \underline{0.0629} & \textbf{69.69} & \underline{0.6671} & \underline{0.6993} \\
HOGformer~\cite{wu2026hogformer} & 32.61 & 0.9181 & 0.0734 & 0.0744 & 69.25 & 0.6436 & 0.6928 \\
MIRAGE~\cite{ren2026mirage} & \textbf{32.95} & \underline{0.9190} & 0.0793 & 0.0773 & 69.26 & 0.6594 & 0.6959 \\
R2R~\cite{wang2026r2r} & 32.52 & 0.9181 & 0.0745 & 0.0730 & 69.35 & 0.6647 & 0.6950 \\
\midrule
\textbf{CLEMENS (Ours)} & 32.50 & 0.9154 & \textbf{0.0462} & \textbf{0.0485} & \underline{69.41} & \textbf{0.6958} & \textbf{0.7018} \\
\bottomrule
\end{tabular*}
\endgroup
\end{minipage}\par\medskip

\newpage
\paragraph{AIO5.}
On AIO5, CLEMENS ranks first on all five perceptual metrics in Table~\ref{tab:aio5-comparison}. Compared with HOGformer, the runner-up on both full-reference perceptual metrics, CLEMENS reduces LPIPS from 0.0667 to 0.0535 and DISTS from 0.0597 to 0.0451. BioIR attains the highest PSNR and SSIM.

\par\medskip\noindent\begin{minipage}{\linewidth}
\centering
\captionof{table}{\textbf{Quantitative comparison on AIO5.} The best and second-best results are shown in bold and underlined, respectively.}
\label{tab:aio5-comparison}
\begingroup
\small
\setlength{\tabcolsep}{4pt}
\begin{tabular*}{\textwidth}{@{\extracolsep{\fill}}lccccccc@{}}
\toprule
Method & PSNR$\uparrow$ & SSIM$\uparrow$ & LPIPS$\downarrow$ & DISTS$\downarrow$ & MUSIQ$\uparrow$ & CLIP-IQA$\uparrow$ & MANIQA$\uparrow$ \\
\midrule
AdaIR~\cite{cui2025adair} & 30.19 & 0.9095 & 0.0891 & 0.0762 & 62.49 & 0.5099 & 0.6312 \\
BioIR~\cite{cui2025bioir} & \textbf{30.88} & \textbf{0.9213} & 0.0753 & 0.0673 & 64.22 & 0.5223 & \underline{0.6508} \\
MoCE-IR~\cite{zamfir2025moceir} & 30.63 & 0.9187 & 0.0779 & 0.0694 & 64.05 & 0.5262 & 0.6455 \\
DOD~\cite{tang2026dod} & 28.87 & 0.9020 & 0.0823 & 0.0692 & 63.73 & \underline{0.5372} & 0.6342 \\
HOGformer~\cite{wu2026hogformer} & 30.37 & 0.9123 & \underline{0.0667} & \underline{0.0597} & 62.82 & 0.5198 & 0.6351 \\
MIRAGE~\cite{ren2026mirage} & \underline{30.73} & 0.9149 & 0.0854 & 0.0728 & 63.30 & 0.5197 & 0.6389 \\
R2R~\cite{wang2026r2r} & 30.47 & \underline{0.9209} & 0.0738 & 0.0684 & \underline{64.42} & 0.5238 & 0.6463 \\
\midrule
\textbf{CLEMENS (Ours)} & 30.48 & 0.9144 & \textbf{0.0535} & \textbf{0.0451} & \textbf{65.32} & \textbf{0.5511} & \textbf{0.6667} \\
\bottomrule
\end{tabular*}
\endgroup
\end{minipage}\par\medskip

\section{Training Data and Sampling}
\label{sec:supp-training-data}

We evaluate CLEMENS on WeatherBench~\cite{guan2025weatherbench}, CDD-11~\cite{guo2025onerestore}, the AIO3~\cite{li2022airnet,potlapalli2023promptir} and AIO5~\cite{zhang2023ingredient,conde2024instructir} all-in-one settings, and CCDD-11~\cite{kim2027cure}.
During second-stage training, we keep the first-stage separator frozen, using DACG-IR~\cite{he2026dacgir} for WeatherBench, CDD-11, and CCDD-11 and BioIR-3D/5D~\cite{cui2025bioir} for AIO3/AIO5.
We first train the one-step diffusion module~\cite{wu2025difix3d}, initialized from pretrained SD-Turbo~\cite{sauer2025add} weights, then freeze it while training the gated skip branch.
We train on a single Nvidia A800 (80\,GB) in BF16 with a batch size of 4 and AdamW, using learning rates of $5\times10^{-6}$ for the diffusion module and $10^{-4}$ for the skip branch.
We use native $512\times512$ inputs on WeatherBench. For the other settings, we resize the shorter side to 512 pixels and take $512\times512$ center crops.
The diffusion module and skip branch are trained for 100k and 20k steps on WeatherBench and for 90k and 40k steps on CCDD-11, respectively.
On CDD-11, we freeze the diffusion module at its 120k-step CDD-11 checkpoint and fine-tune the gated skip branch for 60k steps.

\paragraph{AIO3 and AIO5.}
Table~\ref{tab:supp-aio-training} shows how the training lists are
constructed. For denoising, we use 400 clean images from BSD400
and 4,744 from WED. For each clean image, we create three records
at each Gaussian noise level $\sigma \in \{15,25,50\}$, yielding
15,432 records per level. Each record has a fixed seed derived from
its identifier, so the same noisy input is regenerated when that
record is revisited in a later epoch. For RainTrainL, GoPro, and
LOL-v1, repeated records reference the same input--target pair.
AIO5 retains the full AIO3 list and adds the GoPro and LOL-v1
training pairs with the multiplicities shown in the table.

\par\medskip\noindent\begin{minipage}{\linewidth}
    \centering
    \captionof{table}{\textbf{Training-list construction for AIO3 and AIO5.}
    Percentages are computed from the expanded list for each setting.
    A dash indicates that the degradation is absent from that setting.}
    \label{tab:supp-aio-training}
    \small
    \begin{tabular*}{\textwidth}{@{\extracolsep{\fill}}llrrrr@{}}
        \toprule
        Degradation & Source & Source items & Entries per item
                    & AIO3 records & AIO5 records \\
        \midrule
        Gaussian noise & BSD400~\cite{arbelaez2011bsds} + WED~\cite{ma2017waterloo} & 5,144 & $3 \times 3$
                       & 46,296 (32.50\%) & 46,296 (28.46\%) \\
        Rain & RainTrainL~\cite{yang2017rain} & 200 & 120
             & 24,000 (16.85\%) & 24,000 (14.76\%) \\
        Haze & OTS~\cite{li2019reside} & 72,135 & 1
             & 72,135 (50.65\%) & 72,135 (44.35\%) \\
        Motion blur & GoPro~\cite{nah2017gopro} & 2,103 & 5
                    & \textemdash & 10,515 (6.46\%) \\
        Low light & LOL-v1~\cite{wei2018lol} & 485 & 20
                  & \textemdash & 9,700 (5.96\%) \\
        \midrule
        Total & & &
              & 142,431 & 162,646 \\
        \bottomrule
    \end{tabular*}
\end{minipage}\par\medskip

\paragraph{WeatherBench.}
We use the official training split with one record per input--target
pair. The 41,402 records comprise 13,614 haze pairs (32.88\%),
14,729 rain pairs (35.58\%), and 13,059 snow pairs (31.54\%).

\paragraph{CDD-11.}
We hold out 100 of the 1,183 scenes in the official training split for validation. The remaining 1,083 scenes yield 11,913 training records, with one record per scene for each of the 11 degradation configurations. We shuffle the records without replacement each epoch and form batches from the shuffled list. Each record uses the degraded image as its target with probability 0.2 to train degradation preservation, and the clean image otherwise.

\paragraph{CCDD-11.}
We split the CCDD-11 training partition by scene into 1,065 training and 118 validation scenes using seed 42 and reserve the test partition for evaluation. Each of the five double-degradation combinations provides two removal directions. For each direction, DiFix receives the coarse restoration and the original degraded image, with the paired image that retains only the degradation specified for preservation as the target. At each read, we sample a preserve-both example with probability 0.2. In this mode, the conditions are the original degraded image and its signed difference from the coarse restoration, and the original degraded image is the target.

\paragraph{Batch sampling.}
For each setting, we shuffle the training records without replacement
at the start of each epoch and form batches from that order.
The reported proportions describe the training lists.

\paragraph{Positive and negative mode sampling.}
For each training example, we sample the positive mode with probability
$p_{+}=0.8$ and the negative mode with probability $p_{-}=0.2$.
The mode determines the supervision target $y_m$. In the positive mode,
$y_{+}$ is the clean reference for full restoration or, for selective
restoration on CCDD-11, the paired reference that retains the degradation
specified for preservation. In the negative mode, $y_{-}$ is the
original degraded input.

\paragraph{Loss function and weights.}
For both the one-step diffusion module and the gated skip branch, we
supervise the predicted image $\hat{y}_m$ using a pixel-wise mean
squared error and a VGG-based LPIPS loss~\cite{zhang2018lpips}:
\begin{equation}
    \mathcal{L}
    = \lambda_{\mathrm{pix}}\,
      \mathrm{MSE}(\hat{y}_m, y_m)
    + \lambda_{\mathrm{perc}}\,
      \mathrm{LPIPS}_{\mathrm{VGG}}(\hat{y}_m, y_m).
    \label{eq:supp-restoration-loss}
\end{equation}
We use $\lambda_{\mathrm{pix}}=1$ and $\lambda_{\mathrm{perc}}=1$
in both modes.

\section{Failure Cases}
\label{sec:supp-failure}

\noindent\begin{minipage}{\linewidth}
    \centering
    \includegraphics[width=\linewidth]{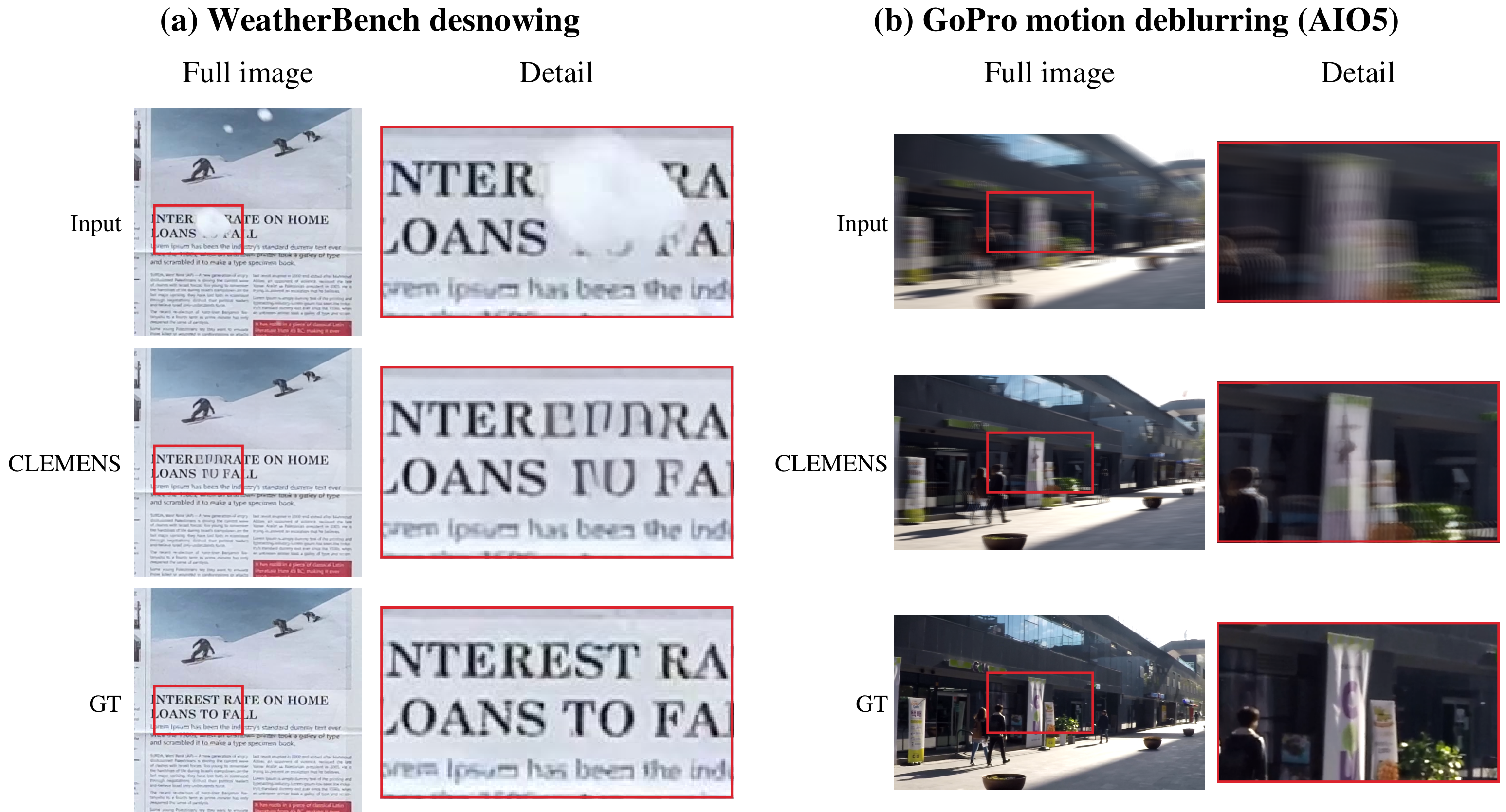}
    \captionof{figure}{\textbf{Failure cases on WeatherBench and GoPro.}
    Red boxes mark the corresponding enlarged regions. GT denotes ground truth.}
    \label{fig:supp-failure}
\end{minipage}\par\smallskip

\noindent\textbf{Desnowing.}
A snowflake partially covers the printed headline in Fig.~\ref{fig:supp-failure}a.
CLEMENS removes the visible snowflake. Several letters in the covered region
have different shapes from those in the ground truth.

\smallskip
\noindent\textbf{Motion deblurring.}
In the GoPro example (Fig.~\ref{fig:supp-failure}b), CLEMENS sharpens the outline
of the standing sign. The printed graphics remain blurred compared with the
ground truth.

\end{document}